\documentclass[10pt,a4paper,twocolumn]{article}
\usepackage[margin=1.8cm,columnsep=0.6cm]{geometry}
\usepackage{amsmath}
\usepackage{iftex}
\ifPDFTeX
  \usepackage[utf8]{inputenc}
  \usepackage[T1]{fontenc}
  \usepackage{mathptmx}
  \usepackage[safe]{tipa}
  \usepackage{newunicodechar}
  \newunicodechar{ɛ}{\textepsilon}
  \newunicodechar{ɔ}{\textopeno}
  \newunicodechar{ɖ}{\textrtaild}
\else
  \usepackage{fontspec}
  \newfontfamily\fonletters{DejaVuSerif}[Extension=.ttf, Scale=0.9,
    BoldFont=DejaVuSerif-Bold, ItalicFont=DejaVuSerif-Italic,
    BoldItalicFont=DejaVuSerif-BoldItalic]
  \usepackage{newunicodechar}
  \newunicodechar{ɛ}{{\fonletters\symbol{"025B}}}
  \newunicodechar{ɔ}{{\fonletters\symbol{"0254}}}
  \newunicodechar{ɖ}{{\fonletters\symbol{"0256}}}
\fi
\usepackage{booktabs}
\usepackage{graphicx}
\usepackage{multirow}
\usepackage{array}
\usepackage{adjustbox} 
\usepackage[font=small,labelfont=bf,skip=3pt]{caption}
\usepackage{enumitem}
\setlist{nosep,leftmargin=1.3em}
\usepackage{microtype}
\usepackage[hidelinks]{hyperref}
\usepackage{url}
\usepackage{titlesec}
\titleformat{\section}{\centering\large\bfseries}{\thesection.}{0.4em}{}
\titleformat{\subsection}{\normalsize\bfseries}{\thesubsection.}{0.4em}{}
\titlespacing*{\section}{0pt}{9pt}{4pt}
\titlespacing*{\subsection}{0pt}{6pt}{2pt}
\newcommand{\wnt}{WER\textsubscript{nt}}
\newcommand{\cnt}{CER\textsubscript{nt}}
\newcommand{\dton}{$\Delta_{\text{ton}}$}
\newcommand{\rton}{$R_{\text{ton}}$}
\newcommand{\finding}[1]{\par\smallskip\noindent\textbf{#1}\enspace}

\title{\vspace{-1.2cm}\textbf{FonBench: A Tone-Aware Benchmark for Fongbe Speech Recognition}}
\author{%
  Fréjus A. A. Laleye\textsuperscript{5}
  \and Izzoudine M. L. Yahaya\textsuperscript{2} \and
  Gaëlle P. Gangbe\textsuperscript{2} \and Imane A. ADEOTI\textsuperscript{2} \and
  Fabroni B. Yoclounon\textsuperscript{4}
  \and Jean-Eudes D. Awanvoeke\textsuperscript{3}
  \and
  Kevin Degila\textsuperscript{1} \and
  Ferdinand Sodokin\textsuperscript{3}  \and
  Anziz A. ADEHAN\textsuperscript{2} \and
  Mathieu SOGLONOU\textsuperscript{3} \and
  Marc-André Loko\textsuperscript{2} \and
  Mahuna Akplogan\textsuperscript{1}
    \\[4pt]
  \textsuperscript{1}{Ministry of Digital Transformation and Innovation, Benin} \\
  \textsuperscript{2}{Agency for Information Systems and Digital
Affairs (ASIN), Benin} \\
 \textsuperscript{3}{Regional Digital Lab, Institute for Inclusive Digital Africa (IIDiA), Benin} \\
 \textsuperscript{4}{IamYourClounon, Benin} \\
  \textsuperscript{5}{Opscidia, France} \\
}
\date{\vspace{-0.9cm}}

\begin{document}
\maketitle

\begin{abstract}
Fongbe (Fon) now has dozens of public speech recognition checkpoints, but
until now there was no shared way to compare them. We present
\emph{FonBench}, an open leaderboard that ranks 87 system configurations from
69 model repositories, spanning nine architecture families, CTC and
encoder--decoder decoders, and system combination, on a private test set of
6{,}382 utterances (13.97\,h, 60 speakers) disjoint from the training data in
clips, speakers and sentences. Fon writes lexical tone with diacritics, so
every system is scored with and without tones. Three findings stand out.
\emph{(i)}~There is a 40-point gap: the best system reaches 13.59\,\% WER,
the best system not trained on the JML corpus 54.10\,\%.
\emph{(ii)}~Data matters far more than architecture or size. Under a common
recipe, four 0.6--1B-parameter encoders, CTC and encoder--decoder alike,
lie within 0.71 WER points of each other, while the same backbones lose 38 to 65 points without in-domain Fon training. Within one model family spanning
300M to 7B parameters, size is unrelated to accuracy ($\rho=-0.05$).
\emph{(iii)}~Tone separates the systems. A tone-free control system shows that
about 54\,\% of Fon words carry a tone mark. JML-trained systems get about 90\,\% of these tones right, the best general-purpose multilingual models 45 to 70\,\%, and 14 of the 18 community models we could assess get essentially
none. A tonal 4-gram LM and ROVER combination each add 1 to 2 points on
top. Submission requires no account, model revisions are pinned, and the
scoring code is shared.
\end{abstract}


\section{Introduction}

Low-resource ASR has a measurement problem before it has a modeling problem.
Self-supervised encoders now cover thousands of
languages~\cite{baevski2020wav2vec,conneau2021xlsr,pratap2024mms,alabi2024afrihubert,boito2024mhubert,omnilingual2025},
and fine-tuned checkpoints for African languages appear on the Hugging Face
Hub every month. Yet for most of these languages nobody can say which
checkpoint actually works, on what kind of speech, or why. Open leaderboards
answered that question for English and a few high-resource
languages~\cite{srivastav2025open}. Their datasets, metrics and text
normalizers do not carry over to a tonal language with a non-Latin-1
alphabet.

Fongbe, a Gbe language spoken mainly in Benin, makes the problem concrete.
Three obstacles get in the way of honest comparison.
\emph{First, contamination.} Public Fon corpora have circulated since 2016 and
several released models were trained on them, so their scores on those
corpora say little about how they handle an unseen
voice~\cite{tseng2025contamination}.
\emph{Second, tone.} Fon orthography marks tone on vowels with diacritics. A
plain WER counts a missing accent as a wrong word, so it cannot tell a system
that hears the wrong syllable from one that hears the right syllable with the
wrong melody. These are different failures with different fixes.
\emph{Third, conventions.} Fon corpora differ in how much tone they
transcribe, and some mark none at all, so raw WERs are not comparable across
corpora.

Our view is that a benchmark is more than a ranking. It is an instrument, and
its value lies in what it lets us \emph{see}. Applied to 87 configurations,
FonBench shows two things a single WER hides: the decisive variable is not
the architecture but what the model has been trained on, and the clearest
line between systems that work and systems that do not is whether they hear
tone.

\noindent Our contributions are:
\begin{enumerate}
\item \textbf{A leaderboard.} FonBench ranks 87 configurations (69
repositories, nine architecture families, CTC and encoder--decoder decoders,
and ROVER combinations) on a private, speaker-disjoint test set, with
anonymous submission and automatic
evaluation.\footnote{\url{https://huggingface.co/spaces/JaimeMaLangue/FonBench}}
\item \textbf{A tone-aware protocol.} Every system is scored with and without
tones by one reference scorer, and we derive from these two scores a simple
estimate of how many tones a system recovers.
\item \textbf{A leak-free evaluation infrastructure.} The public evaluator
never stores transcripts of the private test set.
\item \textbf{A cross-architecture analysis} that separates the effects of
data, architecture, model size, decoder, language model and system
combination, using the controlled comparisons that the leaderboard happens to
contain.
\end{enumerate}

\section{Related work}

\textbf{ASR benchmarks.} SUPERB-style benchmarks evaluate frozen
self-supervised representations on a fixed downstream recipe;
ML-SUPERB~\cite{shi2023mlsuperb} extends this to 143 languages but caps
fine-tuning data at one hour or ten minutes per language.
FLEURS~\cite{conneau2023fleurs} provides read speech in 102 languages, which
do not include Fon. AfriSpeech-200~\cite{olatunji2023afrispeech} targets
African-accented English. The Open ASR Leaderboard~\cite{srivastav2025open}
ranks end-to-end checkpoints with pinned revisions and standardized
normalization; FonBench follows its protocol but replaces English-oriented
normalization with tone-aware scoring. Likhomanenko
\emph{et al.}~\cite{likhomanenko2021rethinking} showed that single-test-set
rankings do not transfer across domains, which is one reason we keep the
test set private and documented rather than public.

\textbf{Fon ASR.} The first Fongbe continuous ASR system used HMM--GMM
acoustic models and $n$-gram LMs on read speech~\cite{laleye2016fongbe}.
OkwuGbé~\cite{dossou2021okwugbe} trained end-to-end models for Fon and Igbo,
and the corpora released since have served as the main fine-tuning resource
for community models. Massively multilingual systems such as
MMS~\cite{pratap2024mms} and Omnilingual ASR~\cite{omnilingual2025} list Fon
among their supported languages. To our knowledge, no prior work compares
these systems on a common, uncontaminated test set or reports how well they
recover tone.

\textbf{Tone in ASR.} For tonal languages, tone is commonly either folded
into the output units (one symbol per toned vowel or syllable) or predicted by
a separate classifier. Larger units such as syllables are one way to give a
CTC model the tone and its segment in a single symbol; one configuration on
FonBench uses them (Section~\ref{sec:systems}).

\section{Benchmark design}

\subsection{Protocol}

A submission is a Hugging Face model repository. Every score is tied to the
exact revision evaluated, and a (model, revision, test set) triple is never
evaluated twice. Models are loaded with \nolinkurl{trust_remote_code=False};
the one documented exception,
\nolinkurl{JaimeMaLangue/JML-fon-asr-w2vbert-600m-syllabes-v1}, runs its own
decoding package pinned to a reviewed version. The evaluator routes each
model to the matching toolkit (Transformers~\cite{wolf2020transformers},
SpeechBrain~\cite{ravanelli2024speechbrain}, or the Omnilingual ASR
package~\cite{omnilingual2025}) from its declared library.

Each row records where it comes from: \emph{evaluated by FonBench};
\emph{imported from J'aime Ma Langue}, computed by the JML team with the same
scoring code; or \emph{outputs supplied by the authors} and scored with the
same code. Whatever the source, every score comes from one scorer with one
text normalization.

Two evaluators share one queue: a dedicated GPU worker for submissions from
the main website, and a Hugging Face Space for anonymous public requests on
shared hardware, which pauses rather than fails when its daily quota runs
out. A static mirror of the leaderboard reads the same database.

\subsection{Test set}

\begin{table}[t]
\centering
\caption{\emph{The FonBench test set. Disjointness is checked against the published identifier lists of the v2.1 training data.}}
\label{tab:dataset}
\small
\begin{adjustbox}{max width=\linewidth}
\begin{tabular}{@{}lr@{}}
\toprule
Test set & JML Fon v2.1\\
\midrule
Utterances & 6{,}382\\
Duration & 13.97\,h\\
Speakers & 60\\
Access & private (aggregate scores only)\\
Disjoint from v2.1 training & clips, speakers, sentences\\
Clips inherited from test v1.0 & 259\\
\bottomrule
\end{tabular}
\end{adjustbox}
\end{table}

The test set, \emph{JML Fon v2.1} (Table~\ref{tab:dataset}), holds 6{,}382
utterances, 13.97 hours and 60 speakers from the JML corpus, collected by
asking speakers to describe images aloud in Fon. The speech is therefore
prompted but not read. Its clips, speakers and sentences are disjoint from
the v2.1 training data, as checked on the published identifier lists. Its
transcriptions are validated by linguists.
259 of its clips come from the former official test set (v1.0), and none of
them is in the v2.1 training data. Its audio is also the test audio of the
Zindi challenge \emph{Frugal Tonal ASR for Fongbe}, whose transcriptions are
never published.

The test set is private for a reason we measured rather than assumed. One of
the test sets we used earlier shared 83\,\% of its utterances with the
training split of a public dataset: any model fine-tuned on that split would
have been scored on data it had seen. A public test set for a language with
few corpora is contaminated sooner or later; a private one, with pinned
revisions and published aggregate scores, keeps the measurement honest.

Speaker identifiers are not voices. On the previous test set, a
voice-similarity audit found that identifiers were assigned per recording
session, so that one physical speaker appeared on both sides of the split
under different identifiers. Identifier disjointness is therefore a necessary
condition, not a proof.

\subsection{Metrics}
\label{sec:metrics}

References and hypotheses go through the same normalization in the JML
reference code. 
We report four error rates: WER and CER computed on the text as written, and
\textbf{\wnt{}} and \textbf{\cnt{}} computed after stripping every tone mark
from both sides (Unicode decomposition, removal of combining marks). Fon
letters such as \emph{ɖ, ɛ, ɔ} are distinct base letters and survive; only
the diacritics fall. The ranking metric is WER with tones: in Fon, a word with
the wrong tone is a different word.

\textbf{Tone-only errors.} The difference \dton{} $=$ WER $-$ \wnt{} counts,
in WER points, the words that are segmentally right but carry a wrong or
missing tone. On its own, \dton{} is hard to read, because a system that gets
few words right also has few chances to get a tone wrong. We therefore
normalize it by what a tone-blind system would lose.

\textbf{Tone recovery.} Let $p$ be the share of reference words that carry at
least one tone mark. A system that outputs no tones gets every such word
wrong, so its WER is close to $\text{\wnt{}} + p\,(100-\text{\wnt{}})$; a
system with perfect tones has WER $=$ \wnt{}. We define the tone recovery
\begin{equation}
R_{\text{ton}} = 1 - \frac{\text{WER}-\text{\wnt{}}}{p\,(100-\text{\wnt{}})},
\end{equation}
which is 1 when every tone is right on the segmentally correct words and 0
when the system is tone-blind. We estimate $p$ from a control system that
the JML team trained without tones
(\nolinkurl{JML-fon-asr-mms-1b-notones-v1}: WER 59.70\,\%, \wnt{} 12.29\,\%),
which gives $p=0.54$. \rton{} is an approximation computed from two published
aggregates, not an alignment-level measure: it degrades when \wnt{} is high,
because insertions and deletions then dominate the alignment. We report it
only for configurations with \wnt{} $\le 65\,\%$.

\subsection{Reproducibility}
\label{sec:repro}

The scoring module and a standalone evaluator, which needs no server or
credential beyond read access to the test set, are published with the Space.
The Space must survive restarts without leaking the private test set, so it
never stores transcripts. Instead it accumulates per-utterance error counts
(hits, substitutions, deletions and insertions at word and character level,
with and without tones), from which every metric is recomputed. Since
alignments are independent across utterances, summing counts over chunks
gives exactly the same scores as a single pass. The Space holds no database
service key either: it writes through security-definer database functions
guarded by a dedicated token, so a malicious model can at worst affect the
public queue.

\section{Evaluated systems}
\label{sec:systems}

\begin{table*}[t]
\centering
\caption{\emph{The 87 configurations ranked on JML Fon v2.1, grouped by architecture family. ``Fon-tuned'' counts the configurations trained on Fon (JML or community); the others are general-purpose. Best and median WER with tones, in \%.}}
\label{tab:arch}
\footnotesize
\setlength{\tabcolsep}{4pt}
\begin{adjustbox}{max width=\linewidth}
\begin{tabular}{@{}>{\raggedright}p{3.0cm}>{\raggedright}p{4.6cm}lrrrrl@{}}
\toprule
Family & Pretraining & Decoder & Configs & Fon-tuned & Best & Median & Best system\\
\midrule
ROVER combination~\cite{fiscus1997rover} & -- (combines 3 to 5 systems) & word voting & 13 & 13 & 13.59 & 14.15 & JML rover5\\
w2v-BERT~2.0~\cite{seamless2023} & contrastive + masked LM, Conformer & CTC & 8 & 8 & 14.31 & 16.37 & JML w2v-BERT syllables\\
wav2vec~2.0 / XLS-R / MMS~\cite{baevski2020wav2vec,conneau2021xlsr,pratap2024mms} & contrastive, quantized latents & CTC & 20 & 13 & 15.10 & 80.28 & JML MMS-1B-cpt\\
Omnilingual ASR, LLM~\cite{omnilingual2025} & contrastive (wav2vec~2.0) & LLM-style enc.-dec. & 16 & 3 & 16.08 & 62.84 & JML omniASR LLM-1B\\
HuBERT / AfriHuBERT~\cite{hsu2021hubert,alabi2024afrihubert} & masked prediction of $k$-means units & CTC & 4 & 2 & 17.61 & 57.45 & JML AfriHuBERT-cpt\\
Whisper~\cite{radford2023whisper} & none (weak supervision) & attention enc.-dec. & 9 & 8 & 55.45 & 94.17 & Griot (LoRA)\\
SpeechBrain models~\cite{ravanelli2024speechbrain} & wav2vec~2.0, Conformer, AfriHuBERT & CTC & 8 & 8 & 69.54 & 78.31 & whettenr bpe-256\\
Omnilingual ASR, CTC~\cite{omnilingual2025} & contrastive (wav2vec~2.0) & CTC & 8 & 0 & 80.25 & 93.47 & omniASR CTC-3B v2\\
SeamlessM4T~v2 encoder~\cite{seamless2023b} & w2v-BERT~2.0 & CTC & 1 & 0 & 96.12 & 96.12 & Simba-S\\
\midrule
Total & & & 87 & 55 & & & \\
\bottomrule
\end{tabular}
\end{adjustbox}
\end{table*}

The leaderboard groups systems by origin. \emph{General-purpose} models (32
configurations) were released without Fon-specific fine-tuning: the
Omnilingual ASR family (24 configurations covering four sizes, two releases,
CTC and LLM decoders), the MMS models (MMS-1B-all and MMS-1B-l1107 ship a
Fon adapter, MMS-1B-fl102 does not), the multilingual Simba models, and
English or French recognizers. \emph{Community} models (23 configurations from
23 repositories) were fine-tuned on Fon by third parties. \emph{J'aime Ma
Langue} models (32 configurations from 14 repositories) were trained by the
JML team on the JML training data. Table~\ref{tab:arch} groups all 87 by
architecture family. We describe the families along the three axes that,
as Section~\ref{sec:arch} shows, matter for Fon: how the encoder was
pretrained, how the decoder emits text, and where Fon enters the pipeline.

\subsection{Self-supervised encoders with CTC}

Forty-nine configurations pair an encoder with a connectionist temporal
classification (CTC) head~\cite{graves2006ctc}. CTC emits one label or a
blank per encoder frame, conditionally independent given the audio. It has no
internal language model, which is a weakness for spelling and a strength for
robustness: a CTC model cannot invent a fluent sentence the audio does not
support.

\textbf{wav2vec~2.0 family} (20 configurations). A convolutional feature
encoder turns the waveform into 20\,ms frames, and a Transformer is trained
to identify the true quantized latent of masked frames among
distractors~\cite{baevski2020wav2vec}. XLS-R~\cite{conneau2021xlsr} and
MMS~\cite{pratap2024mms} scale this recipe to 128 and about 1{,}400
languages. The JML \nolinkurl{MMS-1B-cpt} and \nolinkurl{XLS-R-1B-cpt} models add
continued pretraining (CPT) on Fon audio before full fine-tuning.

\textbf{w2v-BERT~2.0} (8 configurations). A 600M-parameter Conformer
encoder pretrained by Seamless~\cite{seamless2023} with combined contrastive
and masked-prediction losses. The JML team fine-tuned it after CPT, once with
characters and once with syllable units, so that each output symbol carries
a segment and its tone together.

\textbf{HuBERT family} (4 configurations). HuBERT~\cite{hsu2021hubert}
predicts offline $k$-means targets of masked frames.
AfriHuBERT~\cite{alabi2024afrihubert} continues the pretraining of
mHuBERT-147~\cite{boito2024mhubert} on African-language speech; the JML
\nolinkurl{AfriHuBERT-cpt} model, at 95M parameters, is the smallest
Fon-trained encoder on the board.

\textbf{SpeechBrain models} (8 configurations). Community recipes built
with SpeechBrain~\cite{ravanelli2024speechbrain}: wav2vec~2.0 and
AfriHuBERT encoders, streaming Conformers, trained with or without
diacritics.

\textbf{Omnilingual ASR, CTC} (8 configurations). A wav2vec~2.0 encoder
scaled to over 1{,}600 languages and 300M to 7B
parameters~\cite{omnilingual2025}, in two releases (v1 and v2).

\subsection{Encoder--decoder models}

\textbf{Omnilingual ASR, LLM} (16 configurations). The same encoders with an
autoregressive LLM-style decoder~\cite{omnilingual2025}: four sizes, two
releases, an ``Unlimited'' variant for long audio, and a zero-shot variant.
The JML team fine-tuned the 1B v2 model on Fon.

\textbf{Whisper} (9 configurations). An attention encoder--decoder trained on
hundreds of thousands of hours of weakly supervised web
audio~\cite{radford2023whisper}, with a byte-level BPE vocabulary. Fon is
not among its training languages. Eight of the nine configurations are Fon fine-tunes, one of them with low-rank adapters~\cite{hu2022lora}; the ninth, Simba-W, is a multilingual model. Fon vowels
with tone marks have no precomposed Unicode form (\emph{ɛ} with an acute is
two code points), so each costs several bytes and is split across BPE
tokens.

\subsection{System combination}

Thirteen JML configurations combine the hypotheses of three to five of the
systems above by ROVER-style word voting~\cite{fiscus1997rover}, with or
without a KenLM-rescored member. The production system of J'aime Ma Langue,
\nolinkurl{JML-fon-asr-rover-3x-v1}, is one of them (13.71\,\% WER).

\section{Results}

\begin{table*}[t]
\centering
\caption{\emph{Subset of the FonBench ranking on JML Fon v2.1 (87 configurations online). All values in \%, lower is better. Cat.: J J'aime Ma Langue, C community, G general-purpose. \dton{} $=$ WER $-$ \wnt{}; \rton{}: estimated share of tones recovered (Section~\ref{sec:metrics}), shown when \wnt{} $\le 65$.}}
\label{tab:main}
\footnotesize
\setlength{\tabcolsep}{4pt}
\begin{adjustbox}{max width=\linewidth}
\begin{tabular}{@{}rlllrrrrrr@{}}
\toprule
\# & System & Cat. & Family / decoder & WER & \wnt{} & CER & \cnt{} & \dton{} & \rton{}\\
\midrule
1 & JML rover5 (fonasr, w2v-BERT, XLS-R, MMS, omniASR LLM) & J & ROVER & \textbf{13.59} & \textbf{9.20} & \textbf{5.15} & \textbf{4.03} & 4.39 & 0.91\\
2 & JML-fon-asr-rover-3x-v1 (production) & J & ROVER & 13.71 & 9.37 & 5.27 & 4.15 & 4.34 & 0.91\\
10 & JML rover3, w2v-BERT + XLS-R + omniASR LLM, greedy & J & ROVER & 14.22 & 9.69 & 5.37 & 4.20 & 4.53 & 0.91\\
12 & JML w2v-BERT 600M syllables + KenLM + NLM & J & w2v-BERT / CTC & 14.31 & 9.98 & 5.53 & 4.39 & 4.33 & 0.91\\
16 & JML w2v-BERT 600M-cpt + KenLM & J & w2v-BERT / CTC & 15.00 & 10.28 & 5.65 & 4.46 & 4.72 & 0.90\\
17 & JML MMS-1B-cpt + KenLM & J & wav2vec~2.0 / CTC & 15.10 & 10.42 & 5.68 & 4.47 & 4.68 & 0.90\\
20 & JML omniASR LLM-1B v2 & J & omniASR / enc.-dec. & 16.30 & 11.57 & 6.29 & 5.04 & 4.73 & 0.90\\
21 & JML w2v-BERT 600M-cpt & J & w2v-BERT / CTC & 16.33 & 11.37 & 5.79 & 4.58 & 4.96 & 0.90\\
28 & JML AfriHuBERT 95M-cpt & J & HuBERT / CTC & 21.02 & 15.41 & 7.56 & 6.14 & 5.61 & 0.88\\
29 & JaimeMaLangue/JML-fon-asr-mms-1b-kenlm-v1 & J & wav2vec~2.0 / CTC & 50.87 & 39.47 & 17.56 & 13.86 & 11.40 & 0.65\\
30 & omniASR/omniASR\_LLM\_Unlimited\_7B\_v2 & G & omniASR / enc.-dec. & 54.10 & 41.16 & 19.42 & 15.19 & 12.94 & 0.59\\
31 & facebook/mms-1b-l1107 & G & wav2vec~2.0 / CTC & 54.98 & 46.40 & 19.33 & 16.25 & 8.58 & 0.70\\
32 & bivariant/Griot-ASR-W-0.8-ALL & C & Whisper (LoRA) / enc.-dec. & 55.45 & 46.98 & 23.20 & 19.67 & 8.47 & 0.70\\
33 & omniASR/omniASR\_LLM\_7B\_v2 & G & omniASR / enc.-dec. & 57.47 & 42.30 & 20.46 & 15.58 & 15.17 & 0.51\\
36 & JML MMS-1B trained without tones (control) & J & wav2vec~2.0 / CTC & 59.70 & 12.29 & 17.09 & 4.67 & 47.41 & 0.00\\
37 & facebook/mms-1b-all & G & wav2vec~2.0 / CTC & 61.37 & 53.10 & 21.75 & 18.54 & 8.27 & 0.67\\
42 & whettenr/asr-fon-with-diacritics-bpe-256 & C & SpeechBrain / CTC & 69.54 & 48.84 & 30.65 & 23.60 & 20.70 & 0.25\\
48 & whettenr/asr-fon-without-diacritics & C & SpeechBrain / CTC & 77.99 & 47.00 & 30.77 & 19.75 & 30.99 & 0.00\\
52 & omniASR/omniASR\_CTC\_3B\_v2 & G & omniASR / CTC & 80.25 & 69.96 & 34.32 & 27.82 & 10.29 & --\\
53 & Zelyanoth/wav2vec2-bert-fon & C & w2v-BERT / CTC & 80.92 & 52.71 & 29.39 & 18.63 & 28.21 & 0.00\\
64 & chrisjay/fonxlsr & C & wav2vec~2.0 / CTC & 86.59 & 64.48 & 35.97 & 26.82 & 22.11 & 0.00\\
65 & misterkissi/whisper-small-fongbe & C & Whisper / enc.-dec. & 88.04 & 58.77 & 35.33 & 25.60 & 29.27 & 0.00\\
68 & JaimeMaLangue/JML-fon-asr-whisper-1.5b-v1 & J & Whisper / enc.-dec. & 90.68 & 72.48 & 41.13 & 32.11 & 18.20 & --\\
81 & facebook/mms-1b-fl102 (no Fon) & G & wav2vec~2.0 / CTC & 99.62 & 98.84 & 66.25 & 61.39 & 0.78 & --\\
87 & amaniopia/whisper-small-fon-v1 & C & Whisper / enc.-dec. & 138.99 & 138.84 & 136.15 & 147.03 & 0.15 & --\\
\bottomrule
\end{tabular}
\end{adjustbox}
\end{table*}

\subsection{Overall ranking}
\label{sec:overall}

Table~\ref{tab:main} shows a subset of the ranking. Three features dominate.

\finding{A 40-point gap.} The best configuration, a five-system ROVER,
reaches 13.59\,\% WER and 9.20\,\% \wnt{}. The best configuration not trained
on JML data, \nolinkurl{omniASR_LLM_Unlimited_7B_v2}, reaches 54.10\,\%; the
best community model, a Whisper model fine-tuned with LoRA, 55.45\,\%. All 28 configurations below 22\,\% WER, and only those, were trained on the JML
corpus. The median community configuration sits at 84.55\,\% WER, the median
general-purpose one at 83.07\,\%.

\finding{General-purpose models need Fon somewhere.} Models that never saw
Fon are at or near 100\,\% WER: MMS-1B-fl102 99.62\,\%, the French XLSR-53
model 98.44\,\%, the English HuBERT and wav2vec~2.0 models 99.8\,\%. Models
that cover Fon in their multilingual supervision are useful starting points
but not usable systems: 54.98\,\% for MMS-1B-l1107, 61.37\,\% for
MMS-1B-all, 54.10 to 67.12\,\% for the Omnilingual LLM v2 models.

\finding{Some systems produce more errors than words.} Three Whisper
fine-tunes exceed 100\,\% WER, up to 138.99\,\%, meaning they insert more
words than the references contain. One community model outputs nothing
(100\,\% on every metric), and two community repositories, published under
different names, obtain identical scores on every metric.
A leaderboard is also a quality check on the Hub.

\subsection{What drives performance: a cross-architecture view}
\label{sec:arch}

\begin{figure}[t]
\centering
\includegraphics[width=\columnwidth]{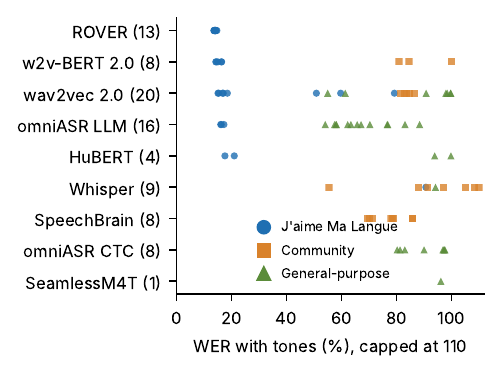}
\caption{\emph{WER of the 87 configurations by architecture family (count in parentheses), colored by origin. In each family the JML team trained, its main models form a separate cluster at 14--21\,\% WER; the few JML points further right are baselines and the tone-free control.}}
\label{fig:families}
\end{figure}

A leaderboard with 87 rows invites a simple question: which design choices
explain the ranking? The systems differ in many respects at once, so most
comparisons are observational. But the leaderboard contains three nearly
controlled comparisons, and they all point the same way
(Fig.~\ref{fig:families}, Table~\ref{tab:controlled}).

\begin{table}[t]
\centering
\caption{\emph{Controlled comparisons on JML Fon v2.1 (WER with tones, \%). (a)~Same JML recipe (continued pretraining on Fon, full fine-tuning), different encoders and decoders. (b)~Same backbone, with and without JML training. (c)~Omnilingual ASR without Fon fine-tuning: size, decoder and release.}}
\label{tab:controlled}
\footnotesize
\setlength{\tabcolsep}{3pt}
\begin{adjustbox}{max width=\linewidth}
\begin{tabular}{@{}llrr@{}}
\toprule
\multicolumn{4}{@{}l}{\emph{(a) Same recipe, different encoders}}\\
Encoder & Decoder & Greedy & + KenLM\\
\midrule
omniASR LLM-1B v2 & enc.-dec. & 16.30 & 16.08\\
w2v-BERT~2.0, 600M & CTC & 16.33 & 15.00\\
MMS-1B & CTC & 16.76 & 15.10\\
XLS-R-1B & CTC & 17.01 & 15.35\\
AfriHuBERT, 95M & CTC & 21.02 & 17.61\\
\midrule
\multicolumn{4}{@{}l}{\emph{(b) Same backbone, different training data}}\\
Backbone & Without JML data & & With\\
\midrule
omniASR LLM-1B v2 & 58.13 (general) & & 16.30\\
MMS-1B & 54.98 / 61.37 (l1107 / all) & & 16.76\\
w2v-BERT~2.0 & 80.92 (community) & & 16.33\\
Whisper & 55.45 (community, LoRA) & & 90.68\\
\bottomrule
\end{tabular}
\end{adjustbox}

\vspace{4pt}
\begin{adjustbox}{max width=\linewidth}
\begin{tabular}{@{}lrrrrr@{}}
\toprule
\multicolumn{6}{@{}l}{\emph{(c) Omnilingual ASR, no Fon fine-tuning}}\\
Size & CTC v1 & CTC v2 & LLM v1 & LLM v2 & LLM Unl.\ v2\\
\midrule
300M & 96.89 & 90.04 & 70.31 & 57.97 & 63.42\\
1B & 97.18 & 83.03 & 88.42 & 58.13 & 62.25\\
3B & 97.42 & 80.25 & 83.10 & 65.71 & 67.12\\
7B & 97.61 & 81.28 & 76.82 & 57.47 & 54.10\\
\bottomrule
\end{tabular}
\end{adjustbox}
\end{table}

\finding{The training data dwarfs everything else.} Holding the recipe fixed
(Table~\ref{tab:controlled}a), four encoders between 600M and 1B parameters,
pretrained with contrastive or masked objectives and decoded with CTC or an
LLM-style decoder, lie within 0.71 WER points of each other (16.30 to
17.01\,\%). Holding the backbone fixed (Table~\ref{tab:controlled}b), the
same omniASR LLM-1B model goes from 58.13\,\% to 16.30\,\% with JML training,
MMS-1B from 54.98\,\% to 16.76\,\%, and w2v-BERT~2.0 from 80.92\,\% (a
community fine-tune) to 16.33\,\%. The data effect, 38 to 65 points, is 50 to 90 times larger than the architecture effect. Here the data effect
includes the domain: a model trained on JML data has heard the same task,
recording conditions and much of the vocabulary as the test set. On a single
test set we cannot separate exposure to the language from exposure to the
domain, and we do not claim to.

\finding{Capacity matters up to a point, then stops mattering.} The one
small encoder of Table~\ref{tab:controlled}a, AfriHuBERT at 95M parameters,
trails the 600M--1B encoders by 4.0 to 4.7 points; with an LM the gap shrinks to 1.5 to 2.6 points. Beyond 600M, more parameters buy nothing measurable.
Without Fon training, size buys nothing at all: across the 20 Omnilingual
configurations of Table~\ref{tab:controlled}c, the rank correlation between
size and WER is $\rho=-0.05$ ($p=0.82$). The 300M LLM v2 model is as good as
the 7B one (57.97 against 57.47\,\%).

\finding{The decoder matters before fine-tuning, not after.} Without Fon
training, the Omnilingual LLM decoder beats its CTC counterpart of the same
size and release by 14.5 to 32.1 points (Table~\ref{tab:controlled}c), and
the v2 release beats v1 by 6.9 to 30.3 points. Once trained on JML data,
the LLM-decoder model and the best CTC model are tied (16.30 against
16.33\,\%). An internal language model helps when the acoustic model is
unsure of the language; it stops helping when the acoustic model has learned
it.

\finding{One family is the exception: Whisper.} Fine-tuned on JML data,
Whisper reaches 90.68\,\%, against about 16\,\% for every other family
trained the same way; its best configuration is a community LoRA fine-tune
at 55.45\,\%. Three Whisper fine-tunes exceed 100\,\% WER. Whisper is the
only family on the board that was not pretrained on audio containing Fon, has
a byte-level vocabulary that fragments every toned vowel, and has an
autoregressive decoder that keeps producing fluent text when it does not
understand the audio~\cite{koenecke2024careless}. We cannot say from the
leaderboard which of these three matters most. We can say that, for Fon,
Whisper is the wrong starting point.

\subsection{Tone}
\label{sec:tone}

\begin{figure}[t]
\centering
\includegraphics[width=\columnwidth]{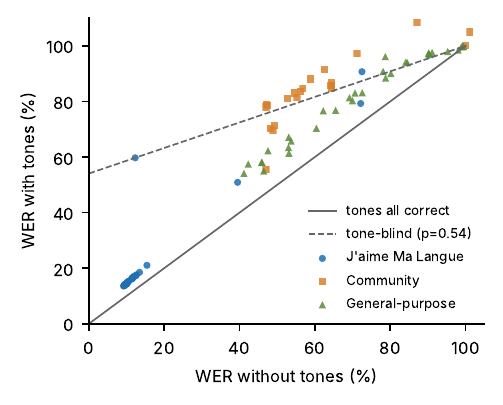}
\caption{\emph{WER with tones against WER without tones for the 86 configurations under 110\,\% WER. On the solid line, every tone is right; on the dashed line, the system recovers no tone ($p=0.54$, estimated from the tone-free JML control system, the isolated point at the top left).}}
\label{fig:tone}
\end{figure}

Figure~\ref{fig:tone} plots each configuration's WER against its \wnt{}. The
two lines are the extremes: on the solid line every tone is right; on the
dashed line no tone is. The JML control system, trained on the same data but
without tones, shows how much is at stake: its \wnt{} is 12.29\,\%, close to
the best systems, but its WER is 59.70\,\%. About 54\,\% of Fon words carry a
tone mark, and a system that ignores tone loses all of them.

The configurations fall into three clear groups.
\emph{JML-trained systems} sit close to the solid line: all 28 configurations below 22\,\% WER recover 88 to 91\,\% of tones (\rton{} $=0.88$--$0.91$), and tone accounts for a quarter to a third of their remaining errors (\dton{} $=4.33$
to 5.61 points). \emph{General-purpose multilingual models} sit in between:
the MMS models with a Fon adapter recover 67 to 70\,\%, the Omnilingual LLM
v2 models 45 to 59\,\%. \emph{Community models} mostly sit on the dashed line:
of the 18 community configurations for which \rton{} can be estimated, 14 are tone-blind (\rton{} $\le 0.05$).
Only the Griot LoRA model (0.70) and the three SpeechBrain models whose output carries diacritics (0.20 to 0.25) recover a meaningful share. The most likely
explanation is the fine-tuning data: the public Fon corpora that most
community models are trained on transcribe little or no tone. A model cannot
learn a distinction its training labels do not make.

Two consequences follow. First, segmental accuracy alone overstates the
community models: \nolinkurl{Zelyanoth/wav2vec2-bert-fon} has a \wnt{} of
52.71\,\%, close to the best general-purpose models, but its WER is 80.92\,\%.
Second, tone is learnable from audio when the labels carry it: every JML-trained family except Whisper, CTC or encoder--decoder, characters or syllables, reaches
the same \rton{} of about 0.9. The remaining tone errors are spread evenly
across architectures; reducing them is a modeling problem that the current
leaderboard does not yet discriminate.

\subsection{Language-model fusion}
\label{sec:lm}

\begin{table}[t]
\centering
\caption{\emph{KenLM fusion on JML-trained models, JML Fon v2.1 (\%). Arrows: greedy $\rightarrow$ with LM. \dton{}: tone-only errors.}}
\label{tab:lm}
\footnotesize
\setlength{\tabcolsep}{3pt}
\begin{adjustbox}{max width=\linewidth}
\begin{tabular}{@{}lccc@{}}
\toprule
Model & WER & \wnt{} & \dton{}\\
\midrule
AfriHuBERT-cpt & 21.02 $\rightarrow$ 17.61 & 15.41 $\rightarrow$ 12.64 & 5.61 $\rightarrow$ 4.97\\
w2v-BERT syllables$^\dagger$ & 16.41 $\rightarrow$ 14.31 & 11.53 $\rightarrow$ 9.98 & 4.88 $\rightarrow$ 4.33\\
MMS-1B-cpt & 16.76 $\rightarrow$ 15.10 & 11.77 $\rightarrow$ 10.42 & 4.99 $\rightarrow$ 4.68\\
XLS-R-1B-cpt & 17.01 $\rightarrow$ 15.35 & 11.90 $\rightarrow$ 10.56 & 5.11 $\rightarrow$ 4.79\\
w2v-BERT-cpt & 16.33 $\rightarrow$ 15.00 & 11.37 $\rightarrow$ 10.28 & 4.96 $\rightarrow$ 4.72\\
omniASR LLM-1B v2 & 16.30 $\rightarrow$ 16.08 & 11.57 $\rightarrow$ 11.40 & 4.73 $\rightarrow$ 4.68\\
\bottomrule
\end{tabular}
\end{adjustbox}
\par\smallskip{\footnotesize $^\dagger$\,KenLM followed by a neural LM; KenLM alone gives 14.48\,\%.}
\end{table}

Six JML models are reported with and without fusion with a KenLM
$n$-gram model~\cite{heafield2011kenlm} (Table~\ref{tab:lm}). The LM always
helps, on segments and on tones alike: \wnt{} falls by 0.17 to 2.77 points,
and tone-only errors by 0.05 to 0.64 points. An LM can only reduce tone
errors if it was trained on tone-marked text; this one evidently was.

The gain shrinks as the acoustic model gets stronger: 3.41 points for the
95M AfriHuBERT model, 1.33 to 1.66 points for the 0.6--1B CTC models, and
0.22 points for the LLM-decoder model, which already carries a language
model of its own. An external LM corrects what the acoustic model does not
know; the better the acoustic model, the less there is to correct. With an
LM, the 95M model closes almost half of its gap to the larger encoders.

\subsection{System combination}

ROVER combination~\cite{fiscus1997rover} gives the top 11 configurations of
the leaderboard. The cleanest comparison is a three-system ROVER of greedy
outputs, w2v-BERT-cpt, XLS-R-1B-cpt and omniASR LLM-1B, which reaches
14.22\,\% WER, against 16.30\,\% for its best member: a gain of 2.08 points,
or 12.8\,\% relative, with no language model. Adding KenLM to the members
then adds almost nothing (14.19\,\%), and going from three to five systems
gains 0.17 points (13.76 to 13.59\,\%). Combination works here because the
members are strong and different (three encoder families, two decoder
types); the errors they do not share are the ones voting removes. ROVER
reduces segmental and tonal errors in the same proportion: \dton{} stays at
4.3 to 4.6 points, the same as its members.

The production system of J'aime Ma Langue is a three-system ROVER at
13.71\,\% WER and 9.37\,\% \wnt{}, 0.12 points behind the best configuration with two fewer systems to run.

\section{Discussion}

Taken together, the results support three claims, each stated so that future
submissions can refute it.

\emph{Claim 1: For Fon today, data is the bottleneck, not architecture.}
Under a common recipe, encoders of different families, objectives and
decoders end within one point of each other, while the same backbones lose
38 to 65 points without in-domain Fon training. Part of this is domain
match, which a single in-domain test set cannot isolate; a second test set
from another collection protocol is needed to measure how much survives a
domain shift. A submission that came within a few points of the top without
JML-like training data would refute the claim.

\emph{Claim 2: Tone is learned when, and only when, the labels carry it.}
Every JML-trained family recovers about 90\,\% of tones; most community
models, trained on corpora with little tone annotation, recover none, even
when their segmental accuracy is respectable. A tone-blind system cannot go
below roughly 54\,\% WER on Fon, whatever its segmental accuracy. A community
model trained on tone-poor data that recovered most tones would refute this.

\emph{Claim 3: Scale without data does not help.} Within the Omnilingual
family, a 7B model is no better than a 300M one on Fon, and decoder design
and model release matter more than size. A size sweep in which accuracy on
Fon improved steadily with parameters, without Fon fine-tuning, would refute
this.

What would move the field? Not, in our reading, a larger multilingual model.
The levers are transcribed Fon speech with consistent tone annotation,
untranscribed Fon audio for continued pretraining, and output units and
combinations that use both. All three are within reach of a local team, as
the top of the leaderboard shows.

\section{Limitations}

FonBench rests on one private test set from one collection protocol, and on
trust in whoever holds it; pinned revisions, public scoring code and recorded
row provenance mitigate but do not remove this. The JML-trained models are
in-domain and the others are not, so the 40-point gap mixes language and
domain effects. Speaker disjointness is checked on identifiers, which on an
earlier version of the corpus did not always correspond to distinct voices.
Some rows were computed by the JML team or from outputs supplied by the
authors, not by the public evaluator. Training data are self-declared for
community models and often missing. \rton{} is an estimate derived from two
aggregate scores, with $p$ estimated from one control system. The leaderboard
does not yet report confidence intervals, per-speaker breakdowns or
inference speed.

\section{Conclusions}

FonBench provides a reproducible, tone-aware leaderboard for Fongbe ASR. On 87
configurations, it shows that what a model has been trained on decides almost
everything: under one recipe, architectures end within a point of each
other; without in-domain Fon data, the same architectures lose 38 points or more; and
without tone in the labels, a model does not learn tone. The best systems
today reach 13.6\,\% WER and recover about 90\,\% of tones. Future work
includes confidence intervals, per-speaker breakdowns and speed measurements
on the leaderboard, a tone error rate computed at alignment level, and
additional test sets covering read, conversational and long-form speech.

\section{Acknowledgments}

This work was carried out within {\it J'aime Ma Langue}, a national programme
for Beninese languages run by the Institute for Inclusive Digital Africa
(IIDiA), through its Regional Lab, in partnership with the Beninese Agency
for Information Systems and Digital Affairs (ASIN) and under the authority of
the Ministry of Digital Affairs of Benin. We thank the Gates Foundation for
its financial support. We also thank the authors of every evaluated model,
the JML data team for the corpus and the language model, and all
contributors to the leaderboard.


\small

\begin{thebibliography}{99}
\setlength{\itemsep}{0pt}

\bibitem{srivastav2025open}
V.~Srivastav, S.~Zheng, E.~Bezzam, E.~Le~Bihan, N.~R.~Koluguri, P.~{\.Z}elasko, S.~Majumdar, A.~Moumen, and S.~Gandhi,
``Open ASR Leaderboard: Towards reproducible and transparent multilingual and long-form speech recognition evaluation,''
\emph{arXiv:2510.06961}, 2025.

\bibitem{conneau2021xlsr}
A.~Conneau, A.~Baevski, R.~Collobert, A.~Mohamed, and M.~Auli,
``Unsupervised cross-lingual representation learning for speech recognition,''
in \emph{Proc. Interspeech}, 2021.

\bibitem{pratap2024mms}
V.~Pratap \emph{et al.},
``Scaling speech technology to 1,000+ languages,''
\emph{Journal of Machine Learning Research}, vol.~25, 2024.

\bibitem{alabi2024afrihubert}
J.~O.~Alabi, X.~Liu, D.~Klakow, and J.~Yamagishi,
``AfriHuBERT: A self-supervised speech representation model for African languages,''
\emph{arXiv:2409.20201}, 2024.

\bibitem{boito2024mhubert}
M.~Zanon~Boito, V.~Iyer, N.~Lagos, L.~Besacier, and I.~Calapodescu,
``mHuBERT-147: A compact multilingual HuBERT model,''
in \emph{Proc. Interspeech}, 2024.

\bibitem{omnilingual2025}
G.~Keren \emph{et al.},
``Omnilingual ASR: Open-source multilingual speech recognition for 1600+ languages,''
\emph{arXiv:2511.09690}, 2025.

\bibitem{tseng2025contamination}
Y.~Tseng, T.~Parcollet, R.~van~Dalen, S.~Zhang, and S.~Bhattacharya,
``Evaluation of LLMs in speech is often flawed: Test set contamination in large language models for speech recognition,''
\emph{arXiv:2505.22251}, 2025.

\bibitem{shi2023mlsuperb}
J.~Shi \emph{et al.},
``ML-SUPERB: Multilingual speech universal performance benchmark,''
in \emph{Proc. Interspeech}, 2023.

\bibitem{conneau2023fleurs}
A.~Conneau \emph{et al.},
``FLEURS: Few-shot learning evaluation of universal representations of speech,''
in \emph{Proc. IEEE Spoken Language Technology Workshop (SLT)}, 2023.

\bibitem{olatunji2023afrispeech}
T.~Olatunji \emph{et al.},
``AfriSpeech-200: Pan-African accented speech dataset for clinical and general domain ASR,''
\emph{Transactions of the Association for Computational Linguistics}, vol.~11, 2023.

\bibitem{likhomanenko2021rethinking}
T.~Likhomanenko \emph{et al.},
``Rethinking evaluation in ASR: Are our models robust enough?''
in \emph{Proc. Interspeech}, 2021.

\bibitem{laleye2016fongbe}
F.~A.~A.~Laleye, L.~Besacier, E.~C.~Ezin, and C.~Motamed,
``First automatic Fongbe continuous speech recognition system: Development of acoustic models and language models,''
in \emph{Proc. Federated Conference on Computer Science and Information Systems (FedCSIS)}, 2016.

\bibitem{dossou2021okwugbe}
B.~F.~P.~Dossou and C.~C.~Emezue,
``OkwuGbé: End-to-end speech recognition for Fon and Igbo,''
in \emph{Proc. AfricaNLP Workshop}, 2021.

\bibitem{wolf2020transformers}
T.~Wolf \emph{et al.},
``Transformers: State-of-the-art natural language processing,''
in \emph{Proc. EMNLP: System Demonstrations}, 2020.

\bibitem{ravanelli2024speechbrain}
M.~Ravanelli \emph{et al.},
``Open-source conversational AI with SpeechBrain 1.0,''
\emph{Journal of Machine Learning Research}, vol.~25, no.~333, 2024.

\bibitem{graves2006ctc}
A.~Graves, S.~Fernández, F.~Gomez, and J.~Schmidhuber,
``Connectionist temporal classification: Labelling unsegmented sequence data with recurrent neural networks,''
in \emph{Proc. International Conference on Machine Learning}, 2006.

\bibitem{baevski2020wav2vec}
A.~Baevski, Y.~Zhou, A.~Mohamed, and M.~Auli,
``wav2vec 2.0: A framework for self-supervised learning of speech representations,''
in \emph{Advances in Neural Information Processing Systems}, vol.~33, 2020.

\bibitem{hsu2021hubert}
W.-N.~Hsu, B.~Bolte, Y.-H.~H.~Tsai, K.~Lakhotia, R.~Salakhutdinov, and A.~Mohamed,
``HuBERT: Self-supervised speech representation learning by masked prediction of hidden units,''
\emph{IEEE/ACM Transactions on Audio, Speech, and Language Processing}, vol.~29, 2021.

\bibitem{seamless2023}
Seamless Communication \emph{et al.},
``SeamlessM4T: Massively multilingual \& multimodal machine translation,''
\emph{arXiv:2308.11596}, 2023.

\bibitem{seamless2023b}
Seamless Communication \emph{et al.},
``Seamless: Multilingual expressive and streaming speech translation,''
\emph{arXiv:2312.05187}, 2023.

\bibitem{radford2023whisper}
A.~Radford, J.~W.~Kim, T.~Xu, G.~Brockman, C.~McLeavey, and I.~Sutskever,
``Robust speech recognition via large-scale weak supervision,''
in \emph{Proc. International Conference on Machine Learning}, 2023.

\bibitem{hu2022lora}
E.~J.~Hu, Y.~Shen, P.~Wallis, Z.~Allen-Zhu, Y.~Li, S.~Wang, L.~Wang, and W.~Chen,
``LoRA: Low-rank adaptation of large language models,''
in \emph{Proc. International Conference on Learning Representations}, 2022.

\bibitem{koenecke2024careless}
A.~Koenecke, A.~S.~G.~Choi, K.~X.~Mei, H.~Schellmann, and M.~Sloane,
``Careless Whisper: Speech-to-text hallucination harms,''
in \emph{Proc. ACM Conference on Fairness, Accountability, and Transparency (FAccT)}, 2024.

\bibitem{fiscus1997rover}
J.~G.~Fiscus,
``A post-processing system to yield reduced word error rates: Recognizer output voting error reduction (ROVER),''
in \emph{Proc. IEEE Workshop on Automatic Speech Recognition and Understanding}, 1997.

\bibitem{heafield2011kenlm}
K.~Heafield,
``KenLM: Faster and smaller language model queries,''
in \emph{Proc. Workshop on Statistical Machine Translation}, 2011.

\end{thebibliography}
\end{document}